\documentclass[12pt,a4paper]{article}

\newenvironment{frontmatter}{}{}
\newcommand\corref[1]{}
\newcommand\cortext[2]{}

\newcommand\address[2][]{}
\providecommand\journal[1]{}
\newcommand\sep{;\;}
\newenvironment{keyword}{\par\noindent\textbf{Keywords:} }{\par}

\usepackage[utf8]{inputenc}
\usepackage{natbib}
\usepackage{amssymb,amsmath,amsthm}
\usepackage{float}
\usepackage{graphicx}
\usepackage{booktabs}
\usepackage{multirow}
\usepackage{hyperref}
\usepackage{mathtools}
\usepackage{enumitem}
\usepackage{xcolor}
\usepackage{tikz}
\usetikzlibrary{arrows.meta,positioning,calc,decorations.pathreplacing,shapes.geometric}
\usepackage{lineno}
\usepackage{setspace}
\newif\ifreview \reviewfalse
\ifreview  \modulolinenumbers[5] \fi

\theoremstyle{definition}

\newfloat{algorithm}{tbp}{loa}
\floatname{algorithm}{Algorithm}

\newcommand{\R}{\mathbb{R}}

\newcommand{\method}{FaP}          
\newcommand{\nt}{n_{\mathrm{t}}}   

\journal{}

\begin{document}
\begin{frontmatter}
\title{Three Bits Are Enough: Training-Free Transform Coding of the Key--Value Cache}
\author{Juan Aparicio$^{a,b,*}$ \and Xavier Barber$^{a,b}$ \and Juanjo Milla$^{b}$}
\maketitle
\thispagestyle{empty}

\bigskip
\noindent$^{a}$ Research Institute for Mathematics, Data Science and Artificial Intelligence (i-MInD), Miguel Hern\'andez University, Avda.~de la Universidad s/n, 03202 Elche (Alicante), Spain\\
$^{b}$ AI Lab Milmoh, Milmoh S.L., Quorum IV Building, UMH Science and Business Park, Avda.~de la Universidad s/n, 03202 Elche (Alicante), Spain\\[6pt]
$^{*}$ Corresponding author: Juan Aparicio (\href{mailto:j.aparicio@umh.es}{j.aparicio@umh.es}).\\
ORCID: J.~Aparicio \href{https://orcid.org/0000-0002-0867-0004}{0000-0002-0867-0004}; X.~Barber \href{https://orcid.org/0000-0003-3079-5855}{0000-0003-3079-5855}.

\begin{abstract}
The key--value (KV) cache dominates the memory of long-context inference and is increasingly stored and shared across memory tiers. We present \method, a training-free transform coder for the KV cache. Tokens of different kinds, such as attention sinks, delimiters and ordinary content, have different statistics, so no single basis
suits them all. The coder therefore learns several principal-component bases per layer and codes each token in the one that represents
it with the least error. Keys are coded in coordinates compatible with the rotary position embedding (RoPE) and weighted by how much
the queries use each direction. \method{} then gives each coefficient between 0 and 8 bits, choosing the split that minimises the measured distortion within the
bit budget (a Lagrangian rule), and charges every piece of metadata to that budget. We compare it with five published
methods under the same prefill, calibration data and bit accounting. The recipe was frozen
on four development models and run unchanged on five instruction-tuned models not used in development, one from a new family. At 3
bits, \method{} keeps 73--83\% of LongBench answers identical to the uncompressed model, against 58--76\% for AATC, the strongest
published transform coder. The gap is significant on every model after Holm correction, and also at 2.7 bits and under chunked
prefill. \method{} wins all 20 comparisons with four 3--3.5-bit baselines (KVTC, WUSH-KV, KIVI-style, Hadamard-int3). In official
LongBench score we detect no difference from the uncompressed model, nor from FP8, which takes 2.7 times more memory, and \method{} stays within 0.6 points of
the original on RULER from 4k to 32k tokens. Real byte buffers decode bit-identically at 3.0 bits per element,
with a resident cache of 0.19 of fp16. Ablations locate where 3-bit caches fail: metadata cost, attention sinks away from
position~0, unseen vocabulary in the first layer, and value sinks.
\end{abstract}

\end{frontmatter}

\ifreview \linenumbers \fi

\section{Introduction}\label{sec:intro}
For every token it processes, an autoregressive transformer keeps one key and one value vector per layer and key--value head. This
key--value (KV) cache grows linearly with context length and with the number of concurrent requests. At long context it, not the
weights, decides how many requests a GPU can serve and how long their prompts can be. In several serving workloads the accelerator
still has compute to spare and runs out of memory first. Compressing the cache therefore turns directly into more useful service
from hardware that has already been paid for: longer contexts, more users per server, and tasks that did not fit before.

The cache is also no longer a transient buffer inside one GPU. Production systems reuse the KV cache of shared prefixes (system
prompts, repositories, earlier turns of a conversation) across requests. They move it between GPU memory, CPU memory and flash
storage, and share it across nodes~\citep{vllm}. A recent reference architecture by IBM, Supermicro and NVIDIA stores the cache on a
shared all-flash tier so that it can be reused across requests, sessions and GPU nodes instead of being recomputed when GPU memory
is exhausted~\citep{ibmkvcache}. Capacity for the cache also shapes in-house deployments: an engineering team serving a coding
assistant to about 2,000 engineers on 56 GPUs reported capping the context at 256k tokens because longer context consumes KV-cache
capacity, and choosing the tensor-parallel degree so as to leave room for the cache~\citep{revolut}. Every bit removed from a cached
element reduces the footprint at each of these tiers and the bytes moved when a prefix is recalled. The two formats deployed today are
8-bit floating point (FP8) in every major serving engine and 4-bit formats on the newest hardware. Formats at 3 bits exist in serving
engines, but their implementers report accuracy drops of up to 20 points on hard reasoning and coding benchmarks and describe them as
poor candidates for production, recommending FP8 as the default~\citep{vllmturboquant}.

What should a compressed cache preserve? For many uses of a language model, and especially for coding agents, the relevant question
is not whether the average benchmark score survives but whether the compressed model \emph{gives the same answer} as the original. One
changed token can break a program or a tool call. We therefore use as primary metric the fraction of answers that are identical,
character for character, to those of the uncompressed model, and report the official task score with confidence intervals
alongside it. The two can disagree: a method may change many answers while keeping the average score, in either direction, and we
show cases of both.

Training-free KV-cache compression has followed three lines. Scalar quantisation codes each channel or token on a uniform grid with
per-group scales~\citep{kivi,kvquant}, often after a rotation that spreads outliers~\citep{quarot}; the FP8 caches of serving engines
belong to this family. Transform coding first changes coordinates, using a calibrated linear basis per layer or across layers,
and then allocates bits unevenly over the coefficients~\citep{kvtc,aatc,wushkv}; low-rank methods are the limit in which the tail is
dropped entirely~\citep{palu,eigenattn,shadowkv,kvcobra}. Token selection, finally, keeps only the cache entries that attention needs,
such as heavy hitters and attention sinks~\citep{h2o,streamingllm}. It is orthogonal to the first two lines and can be combined with
either of them.

Comparisons between these methods are nonetheless hard to read, for two reasons. The first is that papers differ precisely in the
parts of the protocol that dominate quality at 2--3 bits: whether the prompt is attended in full precision during prefill, how many
recent tokens and sinks stay in 16 bits, and whether scales, indices and other metadata are counted in the bit rate. A method that
attends the prompt in full precision, keeps a generous window and leaves its scales out of the budget can look far better than one
that does none of these things, without being a better coder. The second reason is that a method is usually tuned on the same models
on which it is evaluated, so a reader cannot tell how much of a reported gain would survive on a model its authors never saw.

This paper addresses both problems. We introduce \method, a transform coder in which each design choice answers a failure we observed
on real caches (Section~\ref{sec:method}). We evaluate it, together with five published baselines, under one protocol in which every
method shares the same prefill, calibration data and bit accounting, and in which the transform coders also share the same fp16 window
and sink. We then freeze the recipe and run it, without any change, on five instruction-tuned models that were not used
during development. Four of them are other members of the families we developed on (Qwen, Mistral, Gemma and Llama), and the fifth,
Phi-4, comes from a new family.

This paper makes five main contributions, which we describe in turn. The first is the coder itself. \method{} works in RoPE-compatible key coordinates weighted by the energy of the queries,
and fits in every layer several principal-component bases, assigning each token to the one that reconstructs it best. Over the
coefficients of each basis it allocates a staircase of 0 to 8 bits by a Lagrangian rule on measured distortions. Its metadata, a
4-bit per-token gain, 4-bit group exponents and a 1-bit anchor, are cheap enough to be charged to the budget in full, and it adds
escapes for out-of-range tokens, floors that protect directions under-represented in calibration, and a per-layer budget measured
on the model itself (Section~\ref{sec:method}).

The second contribution is the protocol under which it is compared (Section~\ref{sec:protocol}). It takes identity to the uncompressed
answer as primary metric, with official scores and bootstrap intervals alongside; it tests every model separately with exact McNemar
tests and Holm's correction inside families fixed before any data were seen; and it follows a verdict rule under which ties and
losses are reported as such.

The third contribution is evidence that the frozen recipe transfers. On five held-out instruction-tuned models (Qwen3-8B,
Mistral-7B-Instruct-v0.3, Gemma-3-12B-it, Phi-4 and Llama-3.2-3B-Instruct), \method{} at 3 bits keeps 73--83\% of LongBench answers
identical, against 58--76\% for AATC~\citep{aatc}, the strongest published transform coder. The gap is significant on every model,
and it holds at 2.7 bits and under chunked prefill. \method{} also wins all 20 comparisons against four further 3--3.5-bit baselines,
shows no detectable difference from the uncompressed model in official LongBench score, and stays within 0.6 points of it on RULER from 4k to 32k tokens
(Section~\ref{sec:results}).

The fourth contribution is to show that these rates are real bytes and not only counted bits. Every method is packed into byte
buffers at its exact bit widths and decoded bit-identically, so the counted rates are the stored ones, and generation from the packed
cache reduces resident and decoding-peak memory accordingly. We also report the fixed cost of the static tables of \method, which is
larger than that of AATC (Section~\ref{sec:mem}).

The last contribution concerns mechanism. We locate where 3-bit caches fail, namely in the cost of metadata, in attention sinks away
from position~0, in vocabulary unseen in layer~0 and in value sinks, and we report pre-registered ablations on Qwen2.5-7B. With the
final quantiser neither the number of types nor any single component of the recipe has a measurable effect, yet removing all the
components at once brings \method{} down to the level of AATC: the components carry the advantage jointly
(Section~\ref{sec:ablation}).

The paper is organised as follows. Section~\ref{sec:related} reviews related work and Section~\ref{sec:method} specifies the method.
Section~\ref{sec:protocol} describes the evaluation protocol, and Section~\ref{sec:results} reports the results on LongBench, on RULER
and under chunked prefill. Section~\ref{sec:mem} measures the packed cache in real memory, Section~\ref{sec:ablation} analyses
ablations and mechanisms, and Section~\ref{sec:concl} discusses the limitations of the study and concludes.

\section{Related work}\label{sec:related}
Methods that compress the KV cache without retraining fall broadly into two families: those that quantise each coordinate on its
own, and those that first change the basis in which the cache is represented and then allocate bits within it. We review both in
turn, and then explain where \method{} departs from them. The simplest way to shrink the cache is scalar quantisation. KIVI~\citep{kivi} quantises keys per channel and values per token, keeps
a window of recent tokens in 16 bits and attends to the prompt in full precision; our protocol adopts these last two choices for every
method. KVQuant~\citep{kvquant} quantises keys before RoPE with non-uniform per-channel codebooks and a sparse set of outliers.
Rotation-based schemes~\citep{quarot} multiply keys and values by a Hadamard matrix before uniform quantisation, and variants of this
design are now part of local inference engines; our Hadamard-int3 baseline follows it. FP8 in the e4m3 format (4 exponent and 3 mantissa bits) is the default compressed cache in
serving engines~\citep{vllm}, and we include it as an 8-bit reference. TurboQuant~\citep{turboquant}, finally, combines random
rotations with scalar and one-bit residual quantisers.

Closest to our work are the methods that learn a basis on calibration data and allocate bits over its coefficients. KVTC~\citep{kvtc}
fits one PCA over the concatenated keys and values of all layers and allocates bits by dynamic programming, with the storage and
reuse of caches in mind. AATC~\citep{aatc} whitens keys and values with attention-aware weights, takes an SVD per group of heads,
allocates bits globally by reverse water-filling and quantises with per-token scales; an official implementation is
available.
WUSH-KV~\citep{wushkv} derives data-aware rotations for keys and values. Low-rank methods project keys onto a calibrated or
per-sequence subspace and keep only the projected coefficients, or quantise them~\citep{palu,eigenattn,shadowkv}, and
KV-COBRA~\citep{kvcobra} combines a static pre-RoPE SVD basis with rank and bit allocation per head. That pre-RoPE keys are markedly
low-rank and tend to cluster is well documented~\citep{shadowkv,antkv}.

\method{} shares the transform-coding view but departs from these methods in four respects. Instead of one basis per layer it uses a
mixture of bases, assigned token by token, in RoPE-compatible complex coordinates. Its metadata are cheap enough to be charged to the
budget in full, where other coders either pay about one bit per element for them or leave them out. It has explicit mechanisms for
tokens that fall outside the calibrated range. And it measures the budget of each layer on the model, rather than fixing it by
a rule.

Token selection works on a different axis. Eviction methods such as H$_2$O~\citep{h2o} keep the cache entries with the largest
accumulated attention, and StreamingLLM~\citep{streamingllm} showed that a few initial tokens absorb a large share of attention, the
so-called attention sinks. Sinks matter for quantisation as well: they are the reason why every method in our protocol keeps the
first token in fp16, and we found further sinks at positions other than~0 that a quantiser must not clip
(Section~\ref{sec:ablation}).

On the evaluation side, LongBench~\citep{longbench} and RULER~\citep{ruler} are the standard long-context benchmarks for KV
compression. Most papers report the mean task score; few report how many answers change, and few test significance per model. We
follow the official prompts, truncation and scoring of both benchmarks.

\section{Method}\label{sec:method}
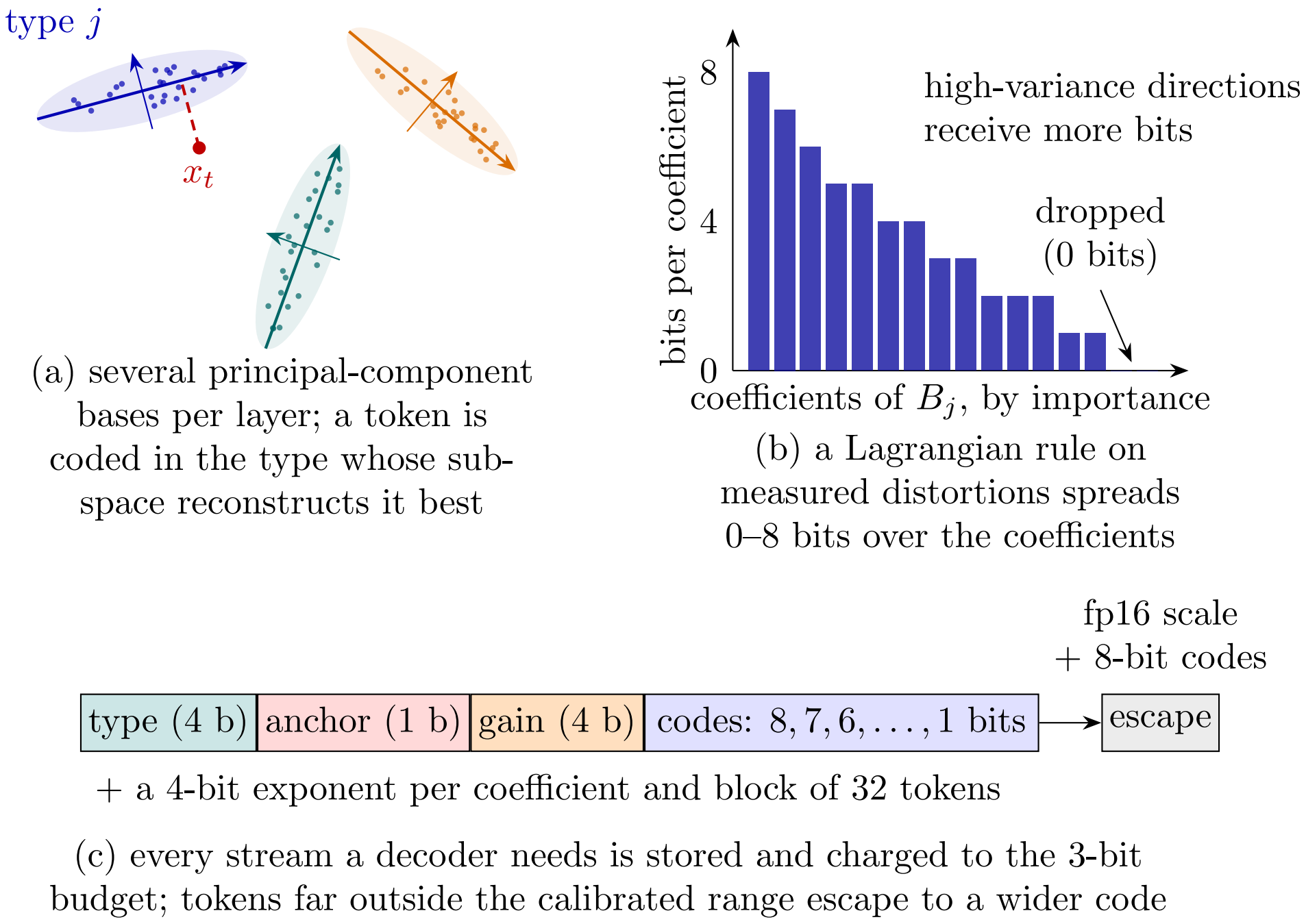
\begin{figure}[t]
\centering
\begin{tikzpicture}[font=\footnotesize, >={Stealth[length=1.8mm]}]
\begin{scope}
  \pgfmathsetseed{11}
  \foreach \cx/\cy/\ang/\col in {1.2/3.1/15/blue!70!black, 4.0/3.0/-40/orange!85!black, 2.75/1.6/70/teal!80!black} {
    \begin{scope}[shift={(\cx,\cy)}, rotate=\ang]
      \fill[\col, opacity=0.10] (0,0) ellipse (1.05 and 0.30);
      \foreach \i in {1,...,26} {
        \pgfmathsetmacro{\u}{0.85*rand}
        \pgfmathsetmacro{\v}{0.20*rand*sqrt(1-(\u/0.9)^2)}
        \fill[\col, opacity=0.7] (\u,\v) circle (0.8pt);
      }
      \draw[\col, thick, ->] (-1.05,0) -- (1.05,0);
      \draw[\col, ->] (0,-0.38) -- (0,0.38);
    \end{scope}
  }
  \coordinate (tok) at (1.75,2.55);
  \fill[red!75!black] (tok) circle (1.8pt);
  \node[red!75!black, below=1pt of tok] {$x_t$};
  \draw[red!75!black, densely dashed, thick] (tok) -- ($(0.186,2.828)!(tok)!(2.214,3.372)$);
  \node[blue!70!black] at (0.35,3.75) {type $j$};
  \node[align=center, text width=5.6cm] at (2.55,-0.25) {(a) several principal-component bases per layer;
    a token is coded in the type whose subspace reconstructs it best};
\end{scope}
\begin{scope}[xshift=6.9cm, yshift=0.4cm]
  \draw[->] (0,0) -- (4.4,0);
  \draw[->] (0,0) -- (0,3.3);
  \node[rotate=90] at (-0.55,1.45) {bits per coefficient};
  \foreach \b [count=\i] in {8,7,6,5,5,4,4,3,3,2,2,2,1,1,0,0} {
    \pgfmathsetmacro{\x}{0.25*\i}
    \fill[blue!60!black, opacity=0.75] (\x-0.1,0) rectangle (\x+0.1,0.36*\b);
  }
  \foreach \y in {0,4,8} \node[left] at (0,0.36*\y) {\y};
  \node at (2.1,-0.3) {coefficients of $B_j$, by importance};
  \node[align=left, anchor=west] at (1.7,2.55) {high-variance directions\\ receive more bits};
  \node[align=center] (dr) at (3.55,1.3) {dropped\\(0 bits)};
  \draw[->] (dr.south) -- (3.85,0.08);
  \node[align=center, text width=5.0cm] at (2.1,-1.15) {(b) a Lagrangian rule on measured distortions
    spreads 0--8 bits over the coefficients};
\end{scope}
\begin{scope}[yshift=-3.0cm, xshift=0.6cm]
  \tikzset{cell/.style={draw, minimum height=0.55cm, inner sep=2pt, anchor=west}}
  \node[cell, fill=teal!20] (t) at (0,0) {type (4 b)};
  \node[cell, fill=red!15] (a) at (t.east) {anchor (1 b)};
  \node[cell, fill=orange!25] (g) at (a.east) {gain (4 b)};
  \node[cell, fill=blue!12, minimum width=3.8cm] (c) at (g.east) {codes: 8,\,7,\,6,\,\dots,\,1 bits};
  \node[cell, fill=gray!15, right=0.6cm of c.east, anchor=west] (e) {escape};
  \draw[->] (c.east) -- (e.west);
  \node[below=2pt of t.south west, anchor=north west] {+ a 4-bit exponent per coefficient and block of 32 tokens};
  \node[above=2pt of e, align=center] {fp16 scale\\+ 8-bit codes};
  \node[align=center, text width=11.5cm] at (5.1,-1.5) {(c) every stream a decoder needs is stored and charged to the
    3-bit budget; tokens far outside the calibrated range escape to a wider code};
\end{scope}
\end{tikzpicture}
\caption{Schematic view of \method{} for one layer. (a) Tokens of different kinds occupy different
regions of the cache space, so the coder fits several principal-component bases, one per type, and codes each token in the one with
the smallest residual. (b) Within a type, coefficients are ordered by importance and receive a staircase of bit depths chosen by a
Lagrangian rule; the tail is dropped. (c) The per-token stream: type index, anchor, gain and codes, plus group exponents and, for rare
out-of-range tokens, an escape.}
\label{fig:method}
\end{figure}

\method{} is a transform coder for the key--value cache of a decoder-only transformer. It is calibrated once per model on a small
generic corpus and then applied, unchanged, to every prompt. In each layer, and separately for keys ($K$) and values ($V$), it first
changes coordinates in a way that respects rotary position embeddings (RoPE) and weights each direction by how much it matters to
attention. It then partitions the tokens into $\nt$ \emph{types}, each with its own orthonormal basis (Section~\ref{sec:types}), and
codes every coefficient with a scalar quantiser whose bit depth is chosen by a Lagrangian rule on a calibration error table
(Section~\ref{sec:stair}). Finally, it redistributes the bit budget across layers according to curves measured on held-out calibration
text (Section~\ref{sec:budget}). Every side-information stream is charged to the budget, and unless stated otherwise the target is
$3.0$ bits per cached element, averaged over $K$ and $V$. Figure~\ref{fig:method} sketches these stages before we define them.

Throughout, a layer has $G$ key--value heads of dimension $D$ and $H=\rho G$ query heads, with $\rho\ge1$ under grouped-query
attention. RoPE rotates the channel pair $(d,d+D/2)$ by a common angle, and $F=D/2$ denotes the number of rotary frequencies. For a
token at position $t$ we write $k_t\in\R^{G\times D}$ for the \emph{pre-RoPE} key and $v_t\in\R^{G\times D}$ for the value.
Calibration uses $N$ tokens of WikiText-103 training text; a disjoint WikiText test split is used only to measure the per-layer
budgets, and no evaluation data is ever used for calibration.

\subsection{Typed principal subspaces}\label{sec:types}
The starting point is the observation that keys can be coded before the rotation if the code itself commutes with RoPE. We pair the
two channels that RoPE rotates together into one complex number, $\kappa_{t,g,f}=k_{t,g,f}+\mathrm{i}\,k_{t,g,f+F}$ for $g\le G$,
$f\le F$. RoPE at position $t$ multiplies $\kappa_{t,g,f}$ by $e^{\mathrm{i}\theta_f t}$, the same phase for every head $g$, so any
linear map that mixes heads \emph{within} one frequency $f$ commutes with RoPE. Our key transforms are block-diagonal over $f$ for
this reason, and the code of a key does not depend on its position.

Not all directions matter equally to attention, however. Let $\bar w_{g,f}$ be the mean squared modulus of the query coordinate at
frequency $f$, averaged over calibration tokens and summed over the $\rho$ query heads that share key head $g$. We code the weighted
vector $x_t=(\bar w_{g,f}^{1/2}\,\kappa_{t,g,f})_{g,f}\in\mathbb{C}^{GF}$, in which distortion is a proxy for distortion in the
attention logits. Values are coded as $u_t=\mathrm{vec}(v_t)\in\R^{GD}$, without weighting.\footnote{A variant that weights values by
$W_O^\top W_O$ per head group was evaluated during development and not retained.}

A single basis per layer, however well weighted, does not fit tokens whose statistics are as different as those of attention sinks,
delimiters and content tokens. We therefore fit, per layer and separately for $K$ and $V$, a mixture of $\nt=16$ linear subspaces by
$k$-subspaces clustering, a local form of principal component analysis. The clustering is initialised by $k$-means (seed~0) and then
alternates two steps: each calibration token is assigned to the subspace with the smallest (weighted) projection residual, and each
subspace is refitted as the leading $r$ principal directions of the tokens assigned to it, with $r=\mathrm{round}(0.75\,GF)$ complex
directions for $K$, taken frequency by frequency, and $r=\mathrm{round}(0.75\,GD)$ for $V$. At coding time each token is assigned to
the type with the smallest residual, and the index costs $\log_2\nt=4$ bits per token for $K$ and another 4 for $V$.

These rank-$r$ subspaces serve only to \emph{assign} types. Once a token has a type $j$, it is coded in a \emph{complete} orthonormal
basis $B_j$ of that type: for $K$, the eigenvectors of the type's $G\times G$ head covariance at each frequency, and for $V$, the full
principal-component basis. The coded coefficients are
\begin{equation}\label{eq:coef}
z_t=\operatorname{diag}(\sigma_j)^{-1}B_j^{\mathsf H}x_t\quad(K),\qquad z_t=B_j^{\top}u_t\quad(V),
\end{equation}
where, for keys, $\sigma_j$ is the per-coefficient root mean square on the calibration tokens of type $j$, with a relative floor of
$10^{-3}\max\sigma_j$. Values are not rescaled, because the static scale introduced below already sets the range of each coefficient.
Each complex key coefficient is coded as its real and imaginary parts with the same bit depth, and a type with fewer than 64
calibration tokens takes the basis fitted on the whole layer.

The first layer needs special care. Layer-0 keys and values depend only on the identity of the token, so a calibration corpus covers
only the identities that happen to occur in it, and a token never seen in calibration can fall far outside the calibrated range. For
layer~0 we therefore calibrate on the full vocabulary, each identity once, together with the corpus, in which each identity appears
at most four times.

\subsection{Quantisation, bit allocation and escapes}\label{sec:stair}
Each coefficient $z_{t,c}$ of type $j$ receives one option $o_{j,c}\in\{0,1,\dots,8\}$. Option~$0$ drops the coefficient, which is then
reconstructed as the anchor described below, and option $b\ge1$ codes it with $b$ bits. The option depends on the type and the
coefficient but not on the token, so it is fixed after calibration and costs nothing to transmit.

When a coefficient is coded, the quantiser proceeds in four steps, each of which adds very little side information. Each token is first
coded relative to an origin, or \emph{anchor}, $a_t\in\{0,\mu_j\}$, where $\mu_j$ is the type centroid: the token is coded with both
origins and keeps the one with the smaller weighted error, at a cost of 1 bit per token, and we write $\tilde z_t=z_t-a_t$. The token
then receives a per-token gain $\gamma_t=2^{-f_t/2}$, with
\[f_t=\operatorname{clip}\Bigl(\Bigl\lfloor-2\log_2\max_c\frac{|\tilde z_{t,c}|}{S_{j,c}}\Bigr\rfloor,\,0,\,14\Bigr),\]
coded with 4 bits, the value $f=15$ being reserved as an escape flag. The gain can only shrink the scale, so that tokens of very small
magnitude, such as sinks, are not coded on a grid sized for typical tokens. Tokens are next grouped in blocks of 32 consecutive
positions, and each pair of block and coefficient carries a 4-bit exponent
\[e=\operatorname{clip}\Bigl(\Bigl\lfloor-2\log_2\max_{t\in\text{block}}\frac{|\tilde z_{t,c}|}{\gamma_tS_{j,c}}\Bigr\rfloor,\,-4,\,11\Bigr),\]
which gives the scale $s_{t,c}=\gamma_t S_{j,c}2^{-e/2}$ at a cost of $4/32$ bits per element. Finally, $\tilde z_{t,c}/s_{t,c}$ is
clipped to $[-1,1]$ and rounded to the nearest point of a symmetric Lloyd--Max codebook $\mathcal{C}_b$ with $2^b$ levels, fitted once
per layer and bit depth on the normalised calibration values of all types and coefficients. The static scale $S_{j,c}$ is the 99th
percentile of $|\tilde z_{t,c}|$ on calibration. Because a type estimated from few tokens underestimates the spread of the tokens it
will meet later, we floor $S_{j,c}$ at half the 99th percentile of a sample of 8192 tokens from the \emph{whole} layer, projected onto
the coordinates of type $j$.

The options themselves are chosen by a Lagrangian rule. For every type $j$, coefficient $c$ and option $o$ we measure on calibration the
mean squared error $D_{j,c}(o)$ in the weighted coordinates $x_t$ (for $K$, that is, the error of $z$ rescaled by $\sigma_{j,c}^2$) or
$u_t$ (for $V$). The cost of option $b\ge1$ is $\ell_b=m\,(b+4/32)$ bits per token, where $m=2$ for a complex key coefficient and $m=1$
for a value coefficient, and $\ell_0=0$. Given a target of $\beta$ bits per element, the options solve
\begin{equation}\label{eq:lagr}
o_{j,c}=\arg\min_{o}\;D_{j,c}(o)+\lambda\,\ell_o,\qquad
\lambda^\star=\min\Bigl\{\lambda:\ \tfrac{1}{GD}\textstyle\sum_j\pi_j\sum_c\ell_{o_{j,c}(\lambda)}\le\beta-\tfrac{4+1}{GD}\Bigr\},
\end{equation}
where $\pi_j$ is the calibration frequency of type $j$ and $(4+1)/(GD)$ accounts for the per-token gain and anchor. The 4-bit type
index is not deducted here. It is added afterwards to the reported rate, as escapes are (Section~\ref{sec:bits}), and amounts to
$4/(GD)$ bits per element, at most 0.008 on the models we use. The multiplier $\lambda^\star$ is found by bisection, with 60 steps on
$\log\lambda$. This is the Lagrangian bit allocation over an arbitrary set of
quantisers~\citep{shoham1988}, the operational counterpart of reverse water-filling~\citep{cover2006,goyal2001}, evaluated here on
measured rather than modelled distortions. The resulting allocation has the shape of a \emph{staircase}: high-variance directions
receive several bits, and the tail receives one bit or none.

\label{sec:escape}Two further mechanisms deal with what calibration cannot anticipate. Some rare tokens, such as value sinks or local
attention sinks, fall far outside the calibrated range of their type. Such a token \emph{escapes} when $\max_c|\tilde z_{t,c}|/S_{j,c}>4$
over its coded coefficients: it is then stored outside the groups, with an fp16 scale and 8-bit uniform codes for all its coded
coefficients, and flagged with $f_t=15$. The extra bits, $16+\sum_c(8-b_c)$ per escaped token, are charged to the budget as they occur.
The second mechanism is a distortion floor. A small type can put a direction in its tail (option~0) because its own calibration
tokens have little energy there, even though other tokens later assigned to the type do. To guard against this we raise each entry of
the error table to at least half of the same quantity measured on the whole-layer sample in the type's coordinates,
$D_{j,c}(o)\leftarrow\max\{D_{j,c}(o),\tfrac12 D^{\mathrm{pool}}_{j,c}(o)\}$, for every option $o$ including $o=0$.

\subsection{Per-layer budget and bit accounting}\label{sec:budget}
Layers differ in how much quantisation error they tolerate, and a uniform budget wastes bits on the tolerant ones. Starting from the
uniform budget $\beta$ for every pair of layer and part in $\{1..L\}\times\{K,V\}$, we move bits between them using curves measured on
the model itself. On two held-out WikiText test sequences we shift the budget of one part in \emph{all} layers by
$\delta\in\{\pm0.25,\pm0.5\}$. Because the prompt is prefilled in original precision, as explained below, the error of each layer
depends only on its own quantisation, so a single forward pass per shift measures every layer at once. For each layer we record the
KL divergence of the attention distribution, which depends on $K$ only, and the relative error of the attention output, which is
additive in $K$ and $V$. The objective is the sum over layers of these two statistics, each normalised by its total at the uniform
budget, and a greedy search moves $0.25$ bits from one layer and part to another for as long as the predicted objective decreases. The
search keeps the total fixed, limits every budget to $\beta\pm0.5$ with a minimum of 1 bit, and lets a value budget give bits away
only if its output error stays below $1.5$ times its uniform-budget value. The new budgets are then validated on a third held-out
sequence and adopted only if the objective falls to at most 0.97 of the uniform one; otherwise the uniform budgets are kept.

\label{sec:bits}The rest of the coding context follows KIVI~\citep{kivi}. The prompt is processed (prefilled) in original precision
and the cache read during decoding is quantised, while the 64 most recent tokens and the first token, which acts as attention
sink~\citep{streamingllm}, are kept in fp16. Their cost is reported separately and vanishes at long context. The bits per element are
computed over $K$ and $V$ and include the codes, the group exponents ($4/32$ per coded element), the per-token gain, anchor and type
index (4, 1 and 4 bits for each of $K$ and $V$, divided by $GD$), and every escape. Since escapes add bits that the allocator does not
see, the value budget of each model is lowered by a fixed per-model offset chosen on calibration data only
(Appendix~\ref{app:voff}). On reserved calibration sequences the resulting mean rate, escapes included, is at most 3.00 bits; on test
data the realised rate can differ slightly from it. A packed implementation (Section~\ref{sec:mem}) writes every stream into real byte
buffers and checks both that the cache reconstructed from the bytes is identical to the simulated one and that the packed size
matches the counted bits.

\section{Evaluation protocol}\label{sec:protocol}
All methods run in the same harness on HuggingFace \texttt{transformers}, which replaces the cached keys and values by their
compressed-and-reconstructed versions and so simulates the stored cache exactly. Every method shares three settings. The prompt is
attended with original keys and values during prefill, and the cache read during decoding is compressed, as in official
KIVI~\citep{kivi}. Calibration uses the same WikiText-103 sequences, eight of 8192 tokens (4096 for Mistral). And every byte that a
decoder would need per token, whether codes, scales, exponents or indices, is counted in the bit rate. The transform coders
(\method{}, AATC, KVTC and WUSH-KV) share a fourth setting, an fp16 window of the 64 most recent tokens plus the first token, whereas
the format references keep their deployed form: the KIVI-style baseline keeps 128 recent tokens and the first token in fp16, as KIVI
does, and Hadamard-int3 and FP8 quantise every prompt token. With every method, generated tokens are kept in fp16 and are not
quantised (Section~\ref{sec:limits}).

We reimplemented each baseline from its paper, including appendices, with unit tests and an equation-to-code checklist, and ran each
at about 3 bits per element including metadata. The transform coders are AATC~\citep{aatc}, at 3 bits and at 2.7 bits; KVTC~\citep{kvtc}, with one PCA over all layers and dynamic-programming bit allocation;
and WUSH-KV~\citep{wushkv}. The format references are a KIVI-style quantiser~\citep{kivi} with 3 bits and groups of
128 (3.25 bits), which is the format of the quantised cache in HuggingFace \texttt{transformers}; a Hadamard rotation
followed by int3 in blocks of 32 (3.5 bits), as in local inference engines; and FP8 e4m3 with unit scale (8 bits), as in serving engines. Two extensions were needed for models outside the scope of the original papers, and both are applied
identically to every method that needs them: one handles models with per-head query and key normalisation (Gemma~3, Qwen3), whose
cached key is the normalised one, and the other chooses AATC's number of heads per group on calibration for Phi-4. Implementation notes
for each baseline are given in Appendix~\ref{app:baselines}.

\begin{figure}[t]
\centering
\begin{tikzpicture}[font=\scriptsize, >={Stealth[length=2mm]},
  box/.style={draw, rounded corners=2pt, align=center, inner sep=4pt, minimum height=2.3cm}]
  \node[box, fill=gray!10, text width=3.5cm] (dev) at (0,0) {\textbf{Development}\\[3pt]4 base models:\\ Qwen2.5-7B, Llama-3.1-8B,\\
    Mistral-7B-v0.1, Gemma-3-4B};
  \node[box, fill=blue!8, text width=2.4cm] (frz) at (4.15,0) {\textbf{Recipe frozen}\\[3pt] plans, tests and\\
    verdict rule fixed\\ before any output};
  \node[box, fill=teal!10, text width=3.8cm] (ho) at (8.45,0) {\textbf{Held-out evaluation}\\[3pt]5 instruction-tuned models\\
    not used in development:\\ Qwen3-8B, Mistral-7B-Instr.,\\ Gemma-3-12B-it, Phi-4,\\ Llama-3.2-3B-Instruct};
  \draw[->, thick] (dev) -- (frz);
  \draw[->, thick] (frz) -- (ho);
  \begin{scope}[shift={(frz.north)}, yshift=0.05cm]
    \draw[thick] (-0.13,0.18) arc (180:0:0.13 and 0.17);
    \fill[blue!60!black] (-0.2,0) rectangle (0.2,0.2);
  \end{scope}
  \node[align=center, below=0.25cm of dev] {every design choice made\\ on LongBench dev splits;\\ then: the same 4 models on 1025\\ unseen LongBench examples};
  \node[align=center, below=0.25cm of frz] {no change\\ after this point};
  \node[align=center, below=0.25cm of ho] {LongBench, RULER 4k--32k,\\ 2.7 bits, chunked prefill};
\end{tikzpicture}
\caption{The evaluation protocol. The recipe was developed on four base models and LongBench development splits, then frozen together
with the evaluation plans, and run without any change on unseen examples of the development models and on five instruction-tuned
models not used in development, of which Phi-4 comes from a new family.}
\label{fig:protocol}
\end{figure}
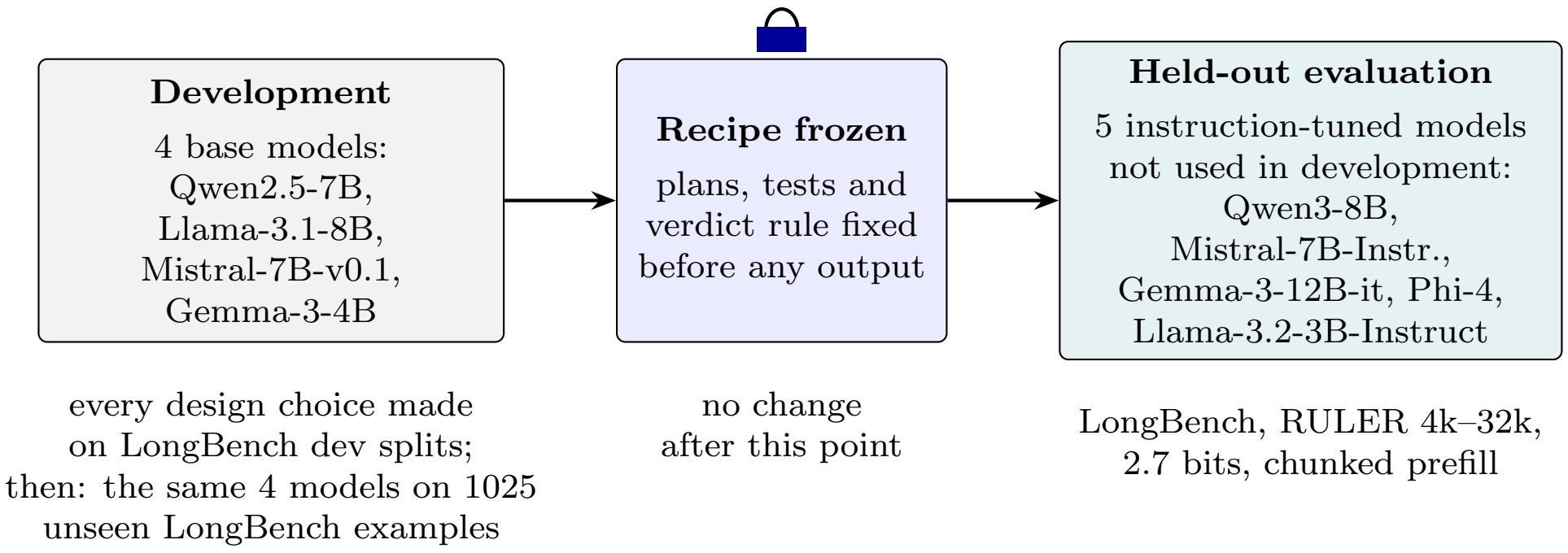

\method{} was developed on four base models, Qwen2.5-7B, Llama-3.1-8B, Mistral-7B-v0.1 and Gemma-3-4B. Development used LongBench
examples (dev splits) disjoint from those reported here, and every design choice was made on those splits. The recipe was then frozen and run, with no further change, in two evaluations. The first applies it to the same four
development models on 1025 LongBench examples never used in development (Table~\ref{tab:j067}). The second applies it to five
instruction-tuned models that were not used in development, namely Qwen3-8B, Mistral-7B-Instruct-v0.3, Gemma-3-12B-it, Phi-4 and
Llama-3.2-3B-Instruct, of which only Phi-4 belongs to a family absent from development, on LongBench and RULER (Tables~\ref{tab:j068}--\ref{tab:ruler}). The per-layer budgets
of Section~\ref{sec:budget} are measured on each model's own WikiText calibration and are part of the recipe, not tuning. Both
evaluation plans, including hypotheses, test families and the verdict rule, were written and frozen before any output of the
corresponding models existed. Figure~\ref{fig:protocol} summarises this sequence.

On LongBench~\citep{longbench} we use 13 English tasks and 1025 questions per model, with the same indices for all models: 260 from a
test split (seed 35) and 765 from an extension (seed 47). We use the official prompts, middle truncation to 8000 tokens and the official
scorers. Instruction-tuned models use their chat template, with one user turn, except for the five tasks where the official
\texttt{pred.py} uses raw prompts; they stop at any end-of-turn token, and at a newline for SAMSum, as in the official chat protocol.
On RULER~\citep{ruler} we use the official code and data scripts, 13 tasks, lengths of 4k, 8k, 16k and 32k tokens (Phi-4 only up to its
16k context) and seed 42. Because of compute we score the first 25 of 100 generated samples per task and length, that is 325 per
length, against RULER's default of 500 per task.

The primary metric is the percentage of answers whose raw generated string is identical to that of the uncompressed model. Alongside
it we report the official LongBench or RULER score, with a paired bootstrap 95\% confidence interval of the difference. Pairs of
methods are compared per model with an exact two-sided McNemar test~\citep{mcnemar} on identity, and Holm's correction~\citep{holm}
is applied inside families fixed in advance by the plan. The primary family compares \method{} with AATC at 3 bits under clean
prefill, with one test per model; the secondary family adds 2.7 bits and chunked prefill, with two tests per model; a third family
holds the four other baselines, with four tests per model; and a fourth compares \method{} with FP8, with one test per model. A
comparison is a \emph{win} if the Holm-adjusted $p<0.05$ with \method{} ahead, a \emph{tie} if \method{} is ahead without
significance, and a \emph{loss} if it is behind. We report every model, including ties and losses, and never pool across models.
RULER is secondary and descriptive: there we report the bootstrap interval of the score difference, and McNemar on full-credit
samples.

\section{Results}\label{sec:results}
We begin with LongBench, on which every family of the plan was run. It gives the
main comparison with AATC, the comparison with the other baselines and with FP8, and the behaviour at a lower rate. RULER then
extends the comparison to 32k tokens, and chunked prefill removes the protection that clean prefill gives to the prompt. Throughout,
identity and official score are read together, model by model.

\subsection{LongBench}\label{sec:lb}
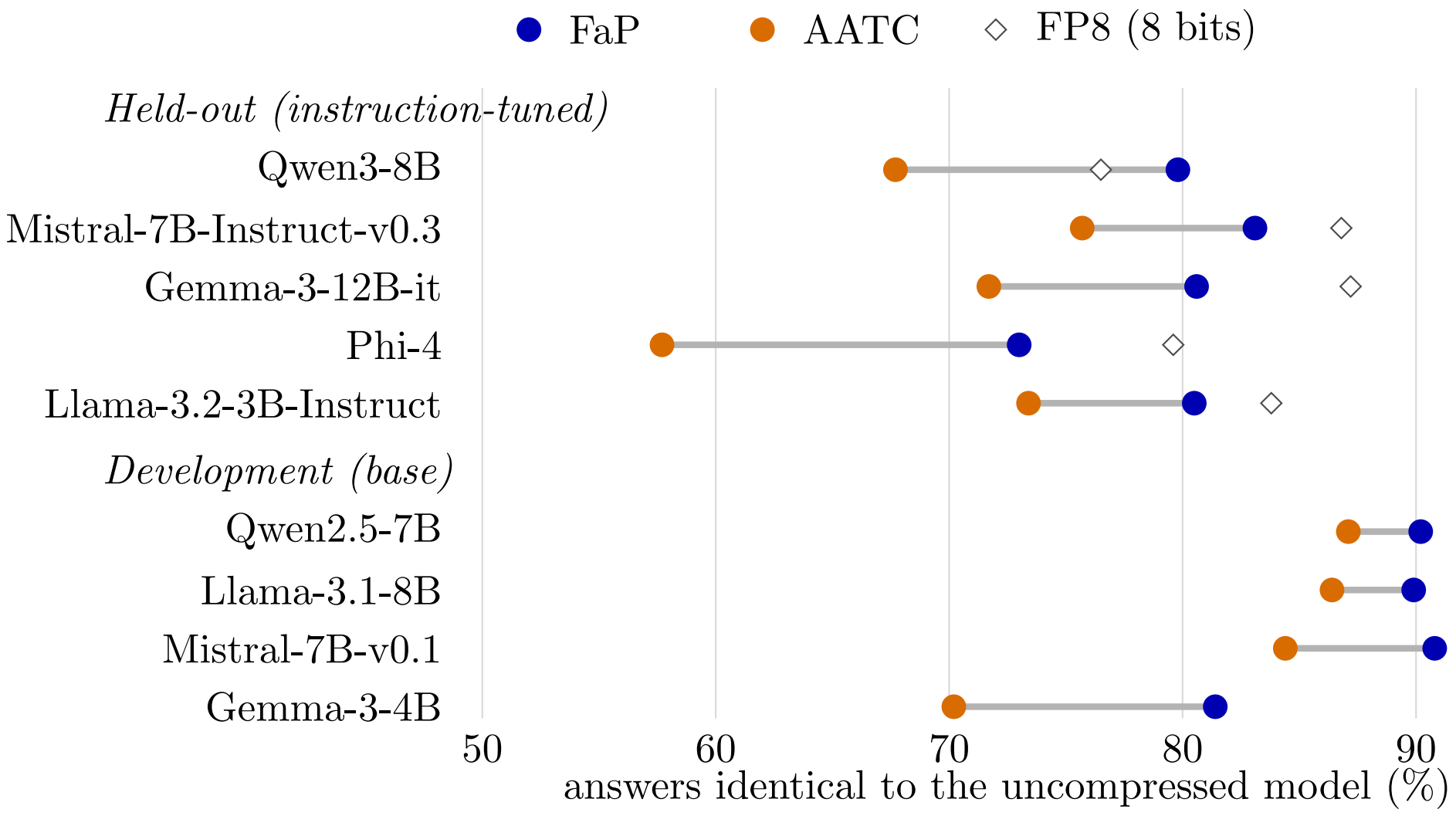
\begin{figure}[t]
\centering
\begin{tikzpicture}[font=\footnotesize, x=0.2cm, y=0.5cm]
  \foreach \v in {50,60,70,80,90} {
    \draw[gray!30] (\v-50,0.4) -- (\v-50,-10.4);
    \node[below] at (\v-50,-10.4) {\v};
  }
  \node at (22.5,-11.6) {answers identical to the uncompressed model (\%)};
  \node[anchor=west, font=\footnotesize\itshape] at (-17,0.0) {Held-out (instruction-tuned)};
  \node[anchor=west, font=\footnotesize\itshape] at (-17,-6.2) {Development (base)};
  \foreach \name/\y/\f/\a/\e in {Qwen3-8B/-1/79.8/67.7/76.5, Mistral-7B-Instruct-v0.3/-2/83.1/75.7/86.8,
      Gemma-3-12B-it/-3/80.6/71.7/87.2, Phi-4/-4/73.0/57.7/79.6, Llama-3.2-3B-Instruct/-5/80.5/73.4/83.8} {
    \node[anchor=east] at (-1,\y) {\name};
    \draw[gray!60, line width=1.6pt] (\a-50,\y) -- (\f-50,\y);
    \node[draw=black!70, fill=white, diamond, inner sep=1.3pt] at (\e-50,\y) {};
    \fill[orange!85!black] (\a-50,\y) circle (3pt);
    \fill[blue!70!black] (\f-50,\y) circle (3pt);
  }
  \foreach \name/\y/\f/\a in {Qwen2.5-7B/-7.2/90.2/87.1, Llama-3.1-8B/-8.2/89.9/86.4,
      Mistral-7B-v0.1/-9.2/90.8/84.4, Gemma-3-4B/-10.2/81.4/70.2} {
    \node[anchor=east] at (-1,\y) {\name};
    \draw[gray!60, line width=1.6pt] (\a-50,\y) -- (\f-50,\y);
    \fill[orange!85!black] (\a-50,\y) circle (3pt);
    \fill[blue!70!black] (\f-50,\y) circle (3pt);
  }
  \begin{scope}[shift={(0,1.4)}]
    \fill[blue!70!black] (2,0) circle (3pt); \node[anchor=west] at (3,0) {\method{}};
    \fill[orange!85!black] (12,0) circle (3pt); \node[anchor=west] at (13,0) {AATC};
    \node[draw=black!70, fill=white, diamond, inner sep=1.3pt] at (22,0) {}; \node[anchor=west] at (23,0) {FP8 (8 bits)};
  \end{scope}
\end{tikzpicture}
\caption{Identity to the uncompressed model at 3 bits on LongBench (1025 examples per model, clean prefill), from
Tables~\ref{tab:j068}, \ref{tab:j067} and~\ref{tab:base}. Each bar joins AATC (orange) and \method{} (blue) on the same model; the gap
is significant on all nine models after Holm correction. Diamonds show FP8 at 8 bits on the held-out models.}
\label{fig:identity}
\end{figure}

Table~\ref{tab:j068} reports the primary family on the held-out models. At 3 bits, \method{} keeps 73.0--83.1\% of answers identical
to the uncompressed model, against 57.7--75.7\% for AATC. The advantage ranges from $+7.1$ points on Llama-3.2-3B to $+15.3$ on Phi-4,
and it is significant on all five models (Holm $p\le5.8\times10^{-8}$). In official LongBench score, by contrast, we detect no
difference between the two methods: every interval of the difference contains zero. The same holds for \method{} against the
uncompressed model, with differences between $-0.14$ and $+0.23$ points (last column of Table~\ref{tab:base}). An interval that contains
zero does not prove that the scores are equal, but it bounds how far apart they can plausibly be. Identity thus separates the methods
where the score does not, and \method{} reproduces the original model more often. The same picture holds on the development models (Table~\ref{tab:j067}), where the frozen recipe, run on unseen
examples, also wins on all four, by $+3.1$ to $+11.1$ points. Figure~\ref{fig:identity} shows the gap model by model.

\begin{table}[t]
\centering
\caption{Held-out instruction-tuned models (recipe frozen, models never used in development). Percentage of LongBench answers
identical to the uncompressed model ($n=1025$ per model), 3~bits, clean prefill. Exact McNemar test, Holm over the five models.
$\Delta$score: \method{} minus AATC in official LongBench score per example (points; paired bootstrap 95\% CI).}
\label{tab:j068}
\resizebox{\textwidth}{!}{%
\begin{tabular}{lccccc}
\toprule
Model & \method & AATC & Holm $p$ & Verdict & $\Delta$score (95\% CI) \\
\midrule
Qwen3-8B & 79.8 & 67.7 & $2.6\times10^{-17}$ & win & $-0.15$ ($-0.63$, $+0.32$) \\
Mistral-7B-Instruct-v0.3 & 83.1 & 75.7 & $1.2\times10^{-8}$ & win & $+0.20$ ($-0.21$, $+0.61$) \\
Gemma-3-12B-it & 80.6 & 71.7 & $7.2\times10^{-11}$ & win & $+0.28$ ($-0.19$, $+0.78$) \\
Phi-4 & 73.0 & 57.7 & $3.9\times10^{-18}$ & win & $+0.65$ ($-0.02$, $+1.34$) \\
Llama-3.2-3B-Instruct & 80.5 & 73.4 & $5.8\times10^{-8}$ & win & $+0.08$ ($-0.21$, $+0.38$) \\
\bottomrule
\end{tabular}}
\end{table}

\begin{table}[t]
\centering
\caption{Development base models with the frozen recipe on 1025 LongBench examples never used in development. Same metric and test
as Table~\ref{tab:j068}, Holm over four models.}
\label{tab:j067}
\resizebox{\textwidth}{!}{%
\begin{tabular}{lccccc}
\toprule
Model & \method & AATC & Holm $p$ & Verdict & $\Delta$score (95\% CI) \\
\midrule
Qwen2.5-7B & 90.2 & 87.1 & $3.8\times10^{-3}$ & win & $+0.26$ ($-0.20$, $+0.73$) \\
Llama-3.1-8B & 89.9 & 86.4 & $9.8\times10^{-4}$ & win & $+0.40$ ($-0.08$, $+0.94$) \\
Mistral-7B-v0.1 & 90.8 & 84.4 & $2.2\times10^{-8}$ & win & $-0.07$ ($-0.53$, $+0.38$) \\
Gemma-3-4B & 81.4 & 70.2 & $2.3\times10^{-16}$ & win & $-0.09$ ($-0.68$, $+0.51$) \\
\bottomrule
\end{tabular}}
\end{table}

Lowering the rate to 2.7 bits does not change the ranking. On the held-out models \method{} keeps 67.1--78.7\% identical against
51.9--69.8\% for AATC at the same rate ($+8.6$ to $+15.2$ points), a win on all five with no detectable difference in score, and on the development models
it again wins all four ($+4.5$ to $+12.0$).

AATC is not the only competitor, and Table~\ref{tab:base} sets \method{} against the four other baselines at 3--3.5 bits on the
held-out models. \method{} wins all 20 comparisons in identity. Its margin is largest over KVTC, at $+20.9$ to $+40.3$ points, followed
by Hadamard-int3 at $+13.3$ to $+27.9$, even though Hadamard-int3 spends 3.5 bits, then WUSH-KV at $+10.5$ to $+18.3$ and the
KIVI-style g128 cache at $+4.1$ to $+13.6$. On the development models it wins all 16 comparisons as well. In official score most of
these comparisons show no detectable difference. The exceptions are two held-out models on which KVTC, the only method whose score drops significantly
below the original, loses to \method{}: Gemma-3-12B, where KVTC falls $0.86$ points below the original and \method{} is ahead by
$+0.96$ (CI $+0.24$/$+1.72$), and Phi-4, where KVTC falls $1.39$ points and \method{} is ahead by $+1.62$ (CI $+0.65$/$+2.63$). On the
development models the Hadamard and WUSH-KV caches collapse on Qwen2.5-7B, with 28.0\% and 58.9\% of answers identical and scores
$12.5$ and $2.5$ points below the original, whereas \method{} is unaffected (90.2\%, $-0.03$).

\begin{table}[t]
\centering
\caption{Held-out models: percentage of LongBench answers identical to the uncompressed model for every method. All comparisons
of \method{} with the four 3--3.5-bit baselines are wins after Holm correction over 20 tests. Bits per element including metadata
are given in parentheses; WUSH-KV stores one fp16 scale per token and head, so it uses 3.125 bits at head dimension 128 and
3.0625 at 256 (Gemma-3-12B). Packed sizes are verified in Section~\ref{sec:mem}. $\Delta$score: \method{} minus the uncompressed model in official LongBench score per example (points; paired bootstrap 95\% CI).}
\label{tab:base}
\small
\setlength{\tabcolsep}{3pt}%
\resizebox{\textwidth}{!}{%
\begin{tabular}{lcccccccc}
\toprule
 & \method{} & AATC & KVTC & WUSH & KIVI & Had. & FP8 & $\Delta$score \\
Model & (3) & (3) & (3) & (3.06--3.13) & (3.25) & (3.5) & (8) & (95\% CI) \\
\midrule
Qwen3-8B & \textbf{79.8} & 67.7 & 50.8 & 61.5 & 66.5 & 51.9 & 76.5 & $+0.07$ ($-0.20$, $+0.40$) \\
Mistral-7B-Inst. & 83.1 & 75.7 & 61.2 & 72.6 & 72.6 & 63.0 & \textbf{86.8} & $+0.06$ ($-0.30$, $+0.40$) \\
Gemma-3-12B-it & 80.6 & 71.7 & 59.7 & 67.4 & 76.5 & 67.3 & \textbf{87.2} & $+0.10$ ($-0.32$, $+0.54$) \\
Phi-4 & 73.0 & 57.7 & 32.7 & 59.7 & 59.4 & 50.2 & \textbf{79.6} & $+0.23$ ($-0.26$, $+0.73$) \\
Llama-3.2-3B-Inst. & 80.5 & 73.4 & 58.5 & 63.0 & 68.7 & 53.6 & \textbf{83.8} & $-0.14$ ($-0.47$, $+0.16$) \\
\bottomrule
\end{tabular}}
\end{table}

FP8 deserves a separate comparison, since it is the format that practitioners actually deploy. It uses 8 bits per element, 2.7 times
the 3 bits of \method. In identity FP8 is ahead on four of the five held-out models, by 3.3 to 6.6 points, which counts as a loss for
\method{} under our rule; on Qwen3-8B, \method{} is ahead instead ($+3.3$, Holm $p=0.028$). Qwen3-8B belongs to the same family as Qwen2.5-7B, on
which we trace the failure of FP8 to a few high-energy key channels (Section~\ref{sec:ablation}); we did not run that diagnostic on
Qwen3-8B. In official score we detect no difference between the two on any of the
five models ($|\Delta|\le0.36$, and every interval contains zero). On the development model Qwen2.5-7B, unit-scale FP8 fails badly (44.8\% identical, $-5.1$ points), a
failure we trace in Section~\ref{sec:ablation} to a few high-energy key channels, and there \method{} is far ahead. At 2.7 times less
memory, \method{} therefore shows no detectable loss of task score against FP8 on the held-out models and gives up a few points of
identity on most of them.

\subsection{Long context: RULER from 4k to 32k tokens}\label{sec:ruler}
LongBench prompts are truncated to 8000 tokens, so we turn to RULER to see whether the picture changes at longer context.
Table~\ref{tab:ruler} gives the official RULER score, averaged over 13 tasks, for every held-out model and length. At 3 bits \method{}
is within 0.6 points of the uncompressed model at every model and length, and at or above it in 10 of the 19 cells. Against AATC the
bootstrap interval of the difference lies above zero at three points: Gemma-3-12B at 32k ($+2.46$; 23 against 7 samples with full
credit for only one of the two methods, $p=0.005$), Phi-4 at 16k ($+1.48$) and Qwen3-8B at 4k ($+0.41$). It lies below zero at two,
Gemma-3-12B at 8k ($-0.65$) and Llama-3.2-3B at 8k ($-0.81$), and in the remaining 14 cells
it contains zero. The largest gain thus appears at the
longest context of the model whose score drops most with length. FP8 stays close to the original everywhere it was run; a time rule
fixed in the plan, which stopped FP8 at 16k whenever the 32k leg would have exceeded two days per model, applied to every model except
Llama-3.2-3B.

\begin{table}[t]
\centering
\caption{RULER (13 tasks, 25 samples per task and length), mean official score. Held-out models, 3~bits, clean prefill. Last
column: \method{} minus AATC with paired bootstrap 95\% CI. FP8 at 32k was run only on Llama-3.2-3B (pre-declared time rule\protect\footnotemark);
Phi-4's context is 16k.}
\label{tab:ruler}
\small
\resizebox{\textwidth}{!}{%
\begin{tabular}{llcccc l}
\toprule
Model & Length & Original & \method & AATC & FP8 & \method$-$AATC \\
\midrule
Qwen3-8B & 4k & 94.67 & 94.77 & 94.36 & 94.15 & $+0.41$ ($+0.00$, $+1.23$) \\
 & 8k & 90.57 & 90.57 & 90.57 & 90.54 & $+0.00$ ($-0.09$, $+0.09$) \\
 & 16k & 91.54 & 91.67 & 92.00 & 91.95 & $-0.33$ ($-1.14$, $+0.25$) \\
 & 32k & 89.81 & 90.39 & 89.79 & -- & $+0.60$ ($-0.46$, $+1.70$) \\
\addlinespace
Mistral-7B-Instruct & 4k & 95.43 & 95.62 & 95.36 & 95.09 & $+0.26$ ($-0.66$, $+1.26$) \\
 & 8k & 91.27 & 91.17 & 90.97 & 90.99 & $+0.20$ ($-0.27$, $+0.70$) \\
 & 16k & 88.12 & 88.12 & 88.28 & 87.95 & $-0.15$ ($-1.12$, $+0.97$) \\
 & 32k & 84.05 & 83.74 & 83.59 & -- & $+0.14$ ($-1.54$, $+1.80$) \\
\addlinespace
Gemma-3-12B-it & 4k & 94.42 & 94.16 & 93.60 & 94.10 & $+0.56$ ($-0.09$, $+1.41$) \\
 & 8k & 91.44 & 91.12 & 91.76 & 91.39 & $-0.65$ ($-1.46$, $-0.05$) \\
 & 16k & 87.98 & 87.40 & 86.28 & 87.83 & $+1.12$ ($-0.60$, $+2.88$) \\
 & 32k & 80.56 & 80.27 & 77.81 & -- & $+2.46$ ($+0.55$, $+4.34$) \\
\addlinespace
Phi-4 & 4k & 91.69 & 91.56 & 91.35 & 91.94 & $+0.21$ ($-1.13$, $+1.54$) \\
 & 8k & 91.63 & 91.30 & 90.83 & 90.48 & $+0.47$ ($-0.91$, $+1.90$) \\
 & 16k & 92.06 & 92.08 & 90.60 & 92.49 & $+1.48$ ($+0.12$, $+2.98$) \\
\addlinespace
Llama-3.2-3B-Instruct & 4k & 87.23 & 87.73 & 87.67 & 87.71 & $+0.06$ ($-0.87$, $+1.14$) \\
 & 8k & 83.73 & 83.48 & 84.29 & 83.97 & $-0.81$ ($-1.57$, $-0.16$) \\
 & 16k & 82.10 & 82.33 & 82.22 & 82.28 & $+0.11$ ($-0.57$, $+0.97$) \\
 & 32k & 75.93 & 76.47 & 76.05 & 75.83 & $+0.42$ ($-0.92$, $+1.76$) \\
\bottomrule
\end{tabular}}
\end{table}
Our plan restricted RULER to \method, AATC and FP8. On LongBench, AATC is the strongest of the 3-bit competitors in identity on three
of the five held-out models; on Gemma-3-12B and Phi-4 the KIVI-style and WUSH-KV caches are ahead of it, by 4.8 and 2.0 points, and
\method{} beats those too (Table~\ref{tab:base}). Running every baseline on RULER would have roughly doubled the cost of the
long-context study.
\footnotetext{The evaluation plan, frozen before any output, ran FP8 at 32k only where the 32k leg with all four configurations
was estimated to take at most 48 hours per model on our hardware. Only Llama-3.2-3B met this bound; on Qwen3-8B the 32k run of the
original model, \method{} and AATC alone took more than two days. The main comparison, \method{} against AATC, is complete at every
length.}

\subsection{Chunked prefill}\label{sec:chunk}
All results so far use clean prefill, in which the prompt is attended in original precision. Serving engines, however, prefill long
prompts in chunks, and each chunk then attends to the already compressed cache of the previous ones, so that quantisation error enters
the representation of the prompt itself. We repeated the 3-bit comparison with chunks of 2048 tokens (Table~\ref{tab:chunk}).

\begin{table}[t]
\centering
\caption{Chunked prefill (2048-token chunks), 3~bits. Percentage identical to the uncompressed model, Holm over the
secondary family (10 tests held-out, 8 development); $\Delta$score as in Table~\ref{tab:j068}.}
\label{tab:chunk}
\small
\resizebox{\textwidth}{!}{%
\begin{tabular}{lcccl}
\toprule
Model & \method & AATC & Verdict & $\Delta$score (95\% CI) \\
\midrule
\multicolumn{5}{l}{\emph{Held-out (instruction-tuned)}}\\
Qwen3-8B & 71.4 & 57.4 & win & $-0.33$ ($-1.21$, $+0.52$) \\
Mistral-7B-Instruct-v0.3 & 77.1 & 65.2 & win & $+0.32$ ($-0.55$, $+1.22$) \\
Gemma-3-12B-it & 74.9 & 60.5 & win & $+0.36$ ($-0.56$, $+1.32$) \\
Phi-4 & 63.4 & 38.4 & win & $+2.59$ ($+1.48$, $+3.73$) \\
Llama-3.2-3B-Instruct & 71.7 & 62.7 & win & $-0.53$ ($-1.29$, $+0.20$) \\
\addlinespace
\multicolumn{5}{l}{\emph{Development (base)}}\\
Qwen2.5-7B & 84.1 & 76.4 & win & $+0.63$ ($-0.25$, $+1.52$) \\
Llama-3.1-8B & 80.7 & 75.7 & win & $-0.54$ ($-1.36$, $+0.27$) \\
Mistral-7B-v0.1 & 85.5 & 76.3 & win & $+0.33$ ($-0.47$, $+1.15$) \\
Gemma-3-4B & 77.3 & 56.2 & win & $-1.46$ ($-2.40$, $-0.53$) \\
\bottomrule
\end{tabular}}
\end{table}

Under chunking \method{} wins in identity on all five held-out models, by $+9.0$ to $+25.0$ points, and on all four development models,
by $+5.0$ to $+21.1$. The gap is larger than with clean prefill because AATC degrades more: on Phi-4 it falls to 38.4\% identical and
2.9 points below the original score, while \method{} keeps 63.4\%, which gives \method{} a significant score advantage of $+2.59$
($+1.48$, $+3.73$).

There is one case that points the other way, and we report it in full. On the development model Gemma-3-4B, \method{} wins clearly in
identity (77.3 against 56.2\%) but loses in official score ($-1.46$; $-2.40$, $-0.53$). There AATC changes 44\% of the answers and yet
scores \emph{above} the uncompressed model ($+0.95$), while \method{} scores 0.51 below it. Per task (Table~\ref{tab:gemmatask}, Appendix~\ref{app:gemma}), the
largest gaps are on multi-hop question answering, HotpotQA and MuSiQue, at about 4.4 points each, where AATC scores above the
uncompressed model while changing half of the answers. We read this as instability of that model's score under perturbation rather
than as better compression. It is, however, the only one of the 27 \method--AATC score comparisons in Tables~\ref{tab:j068}--\ref{tab:chunk}
and the 2.7-bit runs in which the interval excludes zero against \method{}.

\section{Packed cache: real bytes}\label{sec:mem}
Counted bits remain a claim until the cache is actually stored. We therefore instrumented every decision of each quantiser (codebook
index, group exponent, gain, anchor, type index, escape flag and escaped values) without changing its arithmetic, and wrote each
stream into GPU \texttt{uint8} buffers at its exact bit width. The fp16 window and sink are stored as fp16, and the static tables
(bases, codebooks, scales and centroids), which belong to the model and not to the tokens, are reported apart. The cache is then
decoded from the buffers alone and compared bit for bit with the simulated one. All seven methods are packed in the same way, so the
comparison is made at equal accounting.

\begin{table}[t]
\centering
\caption{Bits per element measured on the packed buffers (mean of $K$ and $V$, window excluded), development models, 13
LongBench tasks $\times$ 20 examples. Every packed cache decodes bit-identically to the simulated one.}
\label{tab:mem}
\small
\begin{tabular}{lccccccc}
\toprule
Model & \method{} & AATC & KVTC & WUSH & KIVI & Had. & FP8 \\
\midrule
Qwen2.5-7B & 3.016 & 3.008 & 3.008 & 3.125 & 3.266 & 3.500 & 8.000 \\
Llama-3.1-8B & 2.999 & 3.004 & 3.004 & 3.125 & 3.267 & 3.500 & 8.000 \\
Mistral-7B-v0.1 & 3.001 & 3.004 & 3.004 & 3.125 & 3.253 & 3.500 & 8.000 \\
Gemma-3-4B & 3.019 & 3.004 & 3.004 & 3.063 & 3.267 & 3.500 & 8.000 \\
\bottomrule
\end{tabular}
\end{table}

We ran this procedure on the four development models, on 13 LongBench tasks with 20 examples each from the development split and
with every method at its main setting. Table~\ref{tab:mem} reports the bits per element measured on the buffers, excluding the window.
The decoded cache is identical to the simulated one in every tensor of every prompt, model and method, with no reconstruction failure,
so the quality measured with the simulated cache is the quality of the packed one. The measured sizes also agree with the counted bits.
For \method{} the measured rate is 3.00--3.02 bits, within 0.02 bits of the count, and the residue comes from incomplete 32-token
groups and from the byte padding of each stream. AATC and KVTC measure 3.004--3.008 bits, so \method{} and AATC are compared at equal
real memory to within 0.02 bits per element. Among the other baselines, the KIVI-style g128 cache measures 3.25--3.28 bits, because its
key groups run along tokens and the last, incomplete group costs a full scale; WUSH-KV measures 3.125 (3.0625 on Gemma-3-4B, whose
head dimension is 256), Hadamard-int3 3.5 and FP8 8.

Exact bytes say little about memory in use unless one also generates from them, which is what we did next. The packed cache is
implemented as a \texttt{transformers} cache layer that holds only the \texttt{uint8} buffers, plus the fp16 window, sink and
generated tokens. At every decoding step each layer is rebuilt from its buffers, attended to and discarded. We prefill WikiText-103
validation text in original precision, as in the rest of the paper, at 4k, 8k, 16k and 32k tokens, with three prompts per length,
and generate 64 greedy tokens on Qwen2.5-7B with \method{}, AATC and FP8 at batch size 1. A run counts only if, at the first decoding
step, the keys and values of every layer are bit-identical to those of the simulated cache and all 64 generated tokens are the same;
all 36 packed runs pass. Table~\ref{tab:mem2} gives the memory above the model weights (14.19~GiB), measured with the CUDA allocator.

\begin{table}[t]
\centering
\caption{Generation from the packed cache, Qwen2.5-7B, 64 greedy tokens after a prompt of $T$ tokens, mean of three prompts.
Memory above the model weights (GiB). Per-token cost from the slope of resident memory between 16k and 32k. Capacity: cache tokens
that fit in the budget after weights and static tables, ignoring activations.}
\label{tab:mem2}
\small
\begin{tabular}{lcccc}
\toprule
 & fp16 & FP8 & AATC & \method{} \\
\midrule
Cache per token (KB) & 57.8 & 28.7 & 10.5 & 10.9 \\
Resident cache, $T=32$k & 1.77 & 0.88 & 0.33 & 0.34 \\
Decoding peak, $T=32$k & 1.79 & 0.97 & 0.64 & 0.69 \\
Prefill peak, $T=32$k & 6.11 & 5.22 & 4.68 & 4.68 \\
Static tables (MiB) & 0 & 0 & 57 & 706 \\
\midrule
Capacity, 24~GB (k tokens) & 152 & 306 & 833 & 740 \\
Capacity, 80~GB (k tokens) & 1120 & 2258 & 6187 & 5900 \\
\bottomrule
\end{tabular}
\end{table}

The resident cache costs 57.8~KB per token in fp16, 28.7~KB in FP8, 10.5~KB with AATC and 10.9~KB with \method{}, that is, 0.18 and
0.19 of fp16 for the two 3-bit coders. At 32k tokens the decoding peak falls accordingly, from 1.79~GiB in fp16 to 0.69~GiB with
\method{}, 0.64~GiB with AATC and 0.97~GiB with FP8. Above the resident cache, the packed methods add the single layer that is rebuilt
at each step, a transient that a fused kernel reading the packed format would remove. The overall peak, on the other hand, is reached
in prefill, where the activations of the whole prompt rather than the cache dominate: at 32k it drops only from 6.11~GiB to 4.68~GiB
with either 3-bit method, and chunked prefill (Section~\ref{sec:chunk}) is what bounds these activations in serving engines. Finally,
\method{} stores per-type bases, scales and codebooks for every layer, which amount to 706~MiB for Qwen2.5-7B in single precision,
against 57~MiB for AATC. This cost is paid once per model and does not grow with context or batch size, but it is not negligible at
small budgets. Our decoder is unoptimised PyTorch (2.2~s per token at 32k for \method{}, against 0.10~s for fp16), and we therefore
report no speed.

In terms of capacity, \method{} holds 4.9 times as many cached tokens as fp16 and 2.4 times as many as FP8 at a 24~GB budget, and 4--11\%
fewer than AATC because of its static tables, a gap that shrinks as the budget grows. The static tables are paid once per model: with a
saving of 46.9~KB per token, they are recovered after about 16k cached tokens relative to fp16 and about 42k relative to FP8, that is,
after one or two 32k-token requests. In the setting that motivates this work, where caches are kept in CPU, flash or shared storage
and reused across requests (Section~\ref{sec:intro}), the tables are held once on the GPU while the stored cache grows with every
prefix. There the cost that scales is the per-token one, on which \method{} and AATC are equal (3.009 and 3.008 packed bits per
element). The advantage of \method{} over AATC therefore lies in fidelity at equal memory (Section~\ref{sec:lb}), not in memory
itself.

\section{Ablations and mechanism}\label{sec:ablation}
The design of Section~\ref{sec:method} grew out of failures that we could localise on the development models, using calibration or
development data only, and we begin with them because they explain what each component is for. The first and most consequential
concerned metadata rather than the basis or the allocation. At equal bits of \emph{data}, an early version of our coder had 28--71\%
lower attention-output error than AATC and yet lost to it in identity. The difference turned out to be about one bit per element spent
on fp16 min/max scales, and replacing them with 4-bit logarithmic group exponents and a 4-bit per-token gain
(Section~\ref{sec:stair}) closed the gap.

The second failure came from attention sinks away from position~0. From layer~2 on, Mistral-7B has an attention sink at a position
other than~0, with a hidden state about $800\times$ the median norm. Centring by type pushed that key beyond the range of the quantiser,
and clipping it was catastrophic even at 8 bits. Two parts of the method remove the problem: the 1-bit anchor lets such tokens keep
origin~0, and the escape stores them exactly. A related failure appeared in layer~0, whose keys and values depend only on the identity
of the token. Between 25 and 71\% of the token types in LongBench prompts never occur in the calibration text, and all the clipping in
layer~0 came from them; calibrating layer~0 on the vocabulary removes it. Gemma-3 added two more cases. It has a value sink at
position~1 whose value is 200--750 times the 99th percentile, and local sinks, one to four keys per 2048 positions, in its
sliding-window layers, which receive 40--70\% of the attention. Escapes remove this clipping as well, at no measurable cost in bits on
the other models.

The same kind of analysis explains the failure of FP8 on Qwen2.5-7B reported in Section~\ref{sec:lb}. Unit-scale e4m3 loses most
answers on that model although clipping is negligible, since the largest key is below 448. The loss comes instead from the roughly 6\%
relative precision of e4m3 on a few high-energy key channels, multiplied by very large queries in the same channels: keeping the 8
highest-energy channel pairs in fp16 raises FP8 from 44.6\% to 70.8\% identical.

These findings motivated the components, but they do not show what each component adds to the frozen recipe, and the first
parameter we revisited was the number of types. We had set $\nt=16$ early in development, on projection-only experiments (Mistral-7B,
keys at half rank, no quantisation), where going from 1 to 16 types reduced the NLL penalty by 58\% and further types gave diminishing
returns, and we never retuned it. With the final quantiser, a pre-registered ablation on Qwen2.5-7B (1025 examples) compares
$\nt\in\{1,8,32\}$ with 16, with the type index counted in the budget. The result is null: 90.3, 90.2 and 91.0\% identical against
90.2\% (Holm $p=1$ for all three), and every score interval contains zero. On this model, then, the typed basis is not what separates
\method{} from AATC. We keep 16 types because the value was frozen before the ablation and because its extra cost, 4 bits per token, is
small.

We then ran a pre-registered leave-one-out ablation of the other components on Qwen2.5-7B, with the protocol and the 1025 examples of
Section~\ref{sec:lb}. Each variant removes one component, and the per-layer budget is recomputed by the same rule, so that every variant
stays at 3.0 realised bits per element. The removed components are the per-layer budget (P, Section~\ref{sec:budget}), the distortion
floor (Fa) and the escape (E, both Section~\ref{sec:escape}), the 1-bit anchor (A), the per-type scale floor (SF) and the layer-0
vocabulary calibration (L0). The decision rule was fixed in advance: a component contributes if removing it lowers identity or score
with Holm-adjusted $p<0.05$ over the six variants. So that the variants could be compared within one run, the full recipe and all
variants were rerun with deterministic calibration. The full recipe then keeps 90.6\% of answers identical, against 90.2\% in the main
run of Section~\ref{sec:lb}, which used a non-seeded subsample in one calibration step; the headline figures remain those of the main
run.

\begin{table}[t]
\centering
\caption{Leave-one-out ablation of \method{} on Qwen2.5-7B (1025 LongBench examples, 3 bits). Bits: realised bits per element for
keys/values (mean), escapes included. Identity: \% of answers identical to the uncompressed model; in brackets, answers identical
only with the variant / only with the full recipe; $p$: exact McNemar, Holm over six. Score: mean paired difference in the
official LongBench score against the full recipe, with 95\% bootstrap interval; $p$: paired sign-flip test, Holm over six. Last
column: identity difference against AATC at 3 bits (main-run rows; exact McNemar, Holm over seven). Last row: all six components
removed at once, a separate pre-registered run with one primary test (against AATC); its $p$-values are unadjusted.}
\label{tab:abl}
\resizebox{\textwidth}{!}{%
\begin{tabular}{lcccccc}
\toprule
 & Bits K/V (mean) & Identity (\%) & Holm $p$ & $\Delta$ score & Holm $p$ & vs AATC (Holm $p$) \\
\midrule
Full recipe & 3.19/2.82 (3.00) & 90.6 & -- & -- & -- & $+3.5$ (0.007) \\
$-$P   & 3.01/3.00 (3.00) & 90.8 (26/24) & 1    & $+0.15$ ($-0.15$, $+0.51$) & 1 & $+3.7$ (0.005) \\
$-$Fa  & 3.14/2.86 (3.00) & 89.6 (18/29) & 0.72 & $+0.05$ ($-0.28$, $+0.39$) & 1 & $+2.4$ (0.047) \\
$-$E   & 3.19/2.81 (3.00) & 90.5 (3/4)   & 1    & $-0.04$ ($-0.13$, $+0.02$) & 1 & $+3.4$ (0.007) \\
$-$A   & 3.25/2.76 (3.00) & 90.1 (33/38) & 1    & $+0.23$ ($-0.11$, $+0.62$) & 1 & $+3.0$ (0.010) \\
$-$SF  & 3.14/2.92 (3.03) & 89.5 (13/25) & 0.44 & $+0.05$ ($-0.13$, $+0.28$) & 1 & $+2.3$ (0.047) \\
$-$L0  & 3.19/2.82 (3.00) & 90.6 (7/7)   & 1    & $+0.00$ ($-0.04$, $+0.04$) & 1 & $+3.5$ (0.007) \\
\midrule
Core only (all six removed) & 3.00/3.00 (3.00) & 87.8 (27/56) & 0.002 & $+0.17$ ($-0.14$, $+0.50$) & 0.31 & $+0.7$ (0.57) \\
\bottomrule
\end{tabular}}
\end{table}

Table~\ref{tab:abl} gives the result, and on this model no single component meets the rule: no removal lowers identity or score
significantly. The largest drops are those of the scale floor ($-1.2$ points, Holm $p=0.44$) and of the distortion floor ($-1.1$,
$p=0.72$), and no score interval excludes zero. Removing the escape changes only 7 of the 1025 answers and saves 0.002 bits per element,
so on Qwen2.5-7B the escape rarely triggers. Every variant still keeps significantly more answers identical than AATC (Holm
$p\le0.047$). The advantage over AATC therefore survives the removal of any one component: it is not owed to a single add-on fix tuned
on the development data, and the recipe does not hinge on any one of its parts.

A leave-one-out design cannot, however, detect components that substitute for each other, and so a second pre-registered run removed
all six at once (last row of Table~\ref{tab:abl}). This core alone, with the typed basis, the Lagrangian staircase and the cheap
metadata of Section~\ref{sec:stair}, keeps 87.8\% of answers identical. That is 2.8 points below the full recipe (exact McNemar
$p=0.002$) and not significantly above AATC ($+0.7$ points, $p=0.57$), although its task score is slightly above AATC's ($+0.46$ points,
95\% interval $0.03$ to $0.92$, a secondary comparison). The components therefore carry the advantage over AATC jointly. Each of them
alone costs at most 1.2 points of identity, and none of these losses is significant, but all six together cost 2.8 points, because
they overlap: the anchor and the escape, for instance, both handle tokens far from the calibrated range, so that removing one leaves the
other to do the work. One limit of this analysis remains. The anchor, the escape and the layer-0 calibration were introduced for the
failures observed on Mistral-7B and Gemma-3 described above, and an ablation on Qwen2.5-7B alone cannot show how much each of them is
needed on those models.

\section{Discussion and conclusions}\label{sec:concl}\label{sec:limits}
We have presented \method, a training-free transform coder for the KV cache, and evaluated it under a protocol that fixes the choices
which otherwise dominate 3-bit comparisons: prefill precision, window, sinks, calibration data and metadata accounting. The recipe was
frozen on four development models and then applied unchanged to five instruction-tuned models not used in development, one of
them from a new family. On those held-out models, at 3 bits, \method{} reproduces the uncompressed answer significantly more often than AATC on
every model, and it keeps doing so at 2.7 bits and under chunked prefill. It wins every comparison with four other published
3--3.5-bit methods, shows no detectable difference from the original model in official LongBench score, and stays within 0.6 points of the original RULER score up
to 32k tokens. Against FP8, which takes 2.7 times more memory, we detect no
difference in task score on those models either. These rates are real: the packed cache decodes
bit-identically, stores 10.9~KB per token on Qwen2.5-7B against 57.8~KB in fp16, and holds about five times as many cached tokens in a
fixed budget. Its static tables cost more than AATC's, so its advantage over AATC is fidelity at equal memory rather than memory
itself. On Qwen2.5-7B this advantage survives the removal of any single component of the recipe, but not the removal of all of them,
because the components work jointly and partly substitute for each other.

The study has limits that bear on how these results should be read. The most important is that we simulate the compressed cache in
PyTorch and measure quality and bits, not speed. An attention kernel that reads the packed format, and its latency and throughput in a
serving engine, are left to future work, and compression does not by itself guarantee a speed-up. The memory measurements are also
narrower than the quality measurements: real packed buffers decode bit-identically and match the counted bits, but this was measured on
the four development models only, and peak memory during generation only on Qwen2.5-7B at batch size 1. The static tables of \method{}
(706~MiB on Qwen2.5-7B, in single precision) cost more than those of AATC, and we have not tried storing them at lower precision.
Likewise, the component ablation was run on a single development model; together with the core-only run it shows that the components
matter jointly, but not how the joint effect divides among them, nor how much each component introduced for failures seen on other
models is needed there.

Other limits concern the scope of the evaluation. As in the KIVI protocol, generated tokens stay in the fp16 window and are not
quantised. For LongBench answers this is negligible, but long generations such as reasoning traces would need streaming quantisation,
which we have not evaluated. All nine models are dense transformers with multi-head or grouped-query attention and RoPE;
we have not evaluated multi-head latent attention, KV sharing or sparse attention, nor hybrid models with state-space layers, in which
the KV cache is a smaller share of memory. At 8 bits FP8 keeps more answers identical than \method{} on four of the five held-out models,
with no detectable difference in task score. Finally, all baselines are our own reimplementations under a common protocol, which differs from each paper's own
protocol in prefill, window, sinks and calibration data.

Three lessons from development may be useful beyond this method. The first is to measure the bits of data and of metadata separately,
since a better basis can lose to a worse one because of fp16 scales. The second is that a quantiser must offer a way out for tokens far
from the calibrated range, because attention sinks, value sinks and unseen layer-0 tokens are exactly the entries on which attention
depends. The third is to report identity to the original next to the task score, and to test it model by model, because the two can
disagree in either direction.

Several directions follow naturally from these limits. The most immediate is an attention kernel that reads the packed cache directly,
together with measurements of latency, throughput and prefix-cache capacity in a serving engine. Nothing in the method ties it to
our harness: it is training-free, needs only a short calibration per model, and its packed format is already implemented as a
cache layer of HuggingFace \texttt{transformers} (Section~\ref{sec:mem}). With such a kernel, it could be integrated into serving
engines such as vLLM~\citep{vllm} and into local inference engines, where it would sit naturally in the tiers that store and reuse
prefix caches in CPU memory or on flash, the setting that motivated this work. Storing the static tables of \method{}
in half precision would roughly halve them, to about 350~MiB on Qwen2.5-7B, although the quality would have to be re-evaluated under
the changed reconstruction. Streaming quantisation of generated tokens would extend the method to long reasoning traces, and extensions
to multi-head latent attention and hybrid architectures would test it beyond dense transformers.

\section*{Code availability}
The code and scripts used to produce every number in this paper are available from the corresponding author upon request.

\appendix
\makeatletter
\renewcommand{\@seccntformat}[1]{\ifnum\pdfstrcmp{#1}{section}=0 Appendix~\csname the#1\endcsname:\ \else\csname the#1\endcsname\quad\fi}
\makeatother
\section{Implementation details}\label{app:voff}\label{app:baselines}
This appendix gives the details needed to reproduce the comparison. It first describes the per-model offset that compensates for
the bits spent on escapes, and then how each baseline was implemented within the common harness: the three transform coders, AATC,
KVTC and WUSH-KV, and the three format references.

Escapes add bits that the Lagrangian allocator does not see, and Section~\ref{sec:bits} compensates for them with a per-model offset
subtracted from the value budget only; the key budget is unchanged. For the development models the offset was fixed during
development, at 0 for Qwen2.5-7B and Gemma-3-4B, 0.03 for Llama-3.1-8B and 0.04 for Mistral-7B-v0.1. For the held-out models it was set
by a rule frozen before the held-out runs: the smallest value, in steps of 0.01, for which the mean rate of \method{} over $K$ and $V$,
escapes included, is at most 3.00 bits on twelve reserved WikiText calibration sequences, with no test data involved. The same offset
is used at 2.7 bits, and Table~\ref{tab:voff} lists the values.

\begin{table}[h]
\centering
\caption{Value-budget offset per held-out model and the calibration rate of \method{} (mean of $K$ and $V$, bits per element,
escapes included) with and without it.}
\label{tab:voff}
\begin{tabular}{lccc}
\toprule
Model & Offset & Rate at offset 0 & Rate at chosen offset \\
\midrule
Qwen3-8B & 0.00 & 2.998 & 2.998 \\
Mistral-7B-Instruct-v0.3 & 0.01 & 3.002 & 2.997 \\
Gemma-3-12B-it & 0.01 & 3.002 & 2.997 \\
Phi-4 & 0.01 & 3.001 & 2.996 \\
Llama-3.2-3B-Instruct & 0.01 & 3.003 & 2.998 \\
\bottomrule
\end{tabular}
\end{table}

All baselines share the harness of \method{}: the same calibration sequences, the same prefill and the same accounting rule, under
which every per-token byte that a decoder needs counts towards the rate while per-layer constants such as bases and codebooks do not.
Each module was written from the full paper, including appendices, with an equation-to-code checklist and unit tests covering shape
and dtype, near-zero error at high rate, error decreasing with rate, bit accounting matching the stored symbols, and at least one
property specific to the paper. Where a paper was ambiguous we took the reading most favourable to the baseline. AATC, KVTC and WUSH-KV
use the fp16 window of \method{}, that is, the 64 most recent tokens plus the first token.

AATC~\citep{aatc} factorises, per layer, the uncentred input covariance by Cholesky and the weight matrix by a reduced SVD, so that
the cached latent is the uncentred PCA of $K$ (or $V$); with grouped-query attention the SVD is taken per key--value group. The
attention-aware weights follow Eqs.~(8), (29) and (30) of \citet{aatc}. Bits are allocated by reverse water-filling with integer depths in
$\{0,\dots,16\}$, globally over layers, with equal budgets for $K$ and $V$ and the first three layers protected as prescribed, and the
latents are quantised with a static per-coefficient scale (99th percentile) times a per-token, per-group maximum.

For KVTC~\citep{kvtc}, the pre-RoPE keys (and, separately, the values) of all layers and key--value heads are concatenated per token and
decorrelated by one centred PCA fitted on calibration data, using a randomised PCA of rank 10,000 when the concatenated dimension
exceeds 16,384, as in the paper's Appendix~B. Contiguous blocks of PCA coordinates receive a type from $\{$none, int2, int4, fp8$\}$
chosen by the dynamic programme of the paper's Appendix~B.17, under a per-token budget that includes the 16-bit scales and offsets. The
lossless DEFLATE stage does not change the reconstruction and is not simulated, so its gain is not credited to KVTC's rate. For
Gemma-3-12B the concatenated dimension is $p=98{,}304$, and the full-size copies made when computing the mean in double precision and
centring the data exhausted host memory. We replaced these steps by a chunked mean and an in-place subtraction, after verifying that
calibration and reconstruction are bit-identical to the original code on a small test configuration.

For WUSH-KV~\citep{wushkv}, two dense invertible transforms are built for each layer and key--value head from second-order statistics of
both factors of the product in which each tensor is used, keys with queries after RoPE and values with $W_o$, following Eq.~(1) and
Sections~5.1--5.2 of \citet{wushkv} and the construction of the official WUSH code. The key transform acts after RoPE, the value transform is
folded into $W_v$ and $W_o$, and the coefficients are quantised per token and per head with the scalar quantiser of the paper.

The three format references are simpler. The KIVI-style quantiser rounds each number to one of eight levels between the minimum and
the maximum of its group of 128, and stores a 16-bit scale and offset per group, which gives 3.25 bits per element. As in KIVI, key
groups run along the tokens of each channel, before RoPE, and value groups run along the channels of each token, and the 128 most
recent tokens and the first token stay in fp16. Hadamard-int3, in the style of llama.cpp, first mixes the head dimension of the keys,
after RoPE, and of the values with a normalised Hadamard rotation, and then rounds each block of 32 numbers to a 3-bit integer with
one symmetric 16-bit scale per block (3.5 bits). FP8 casts keys, after RoPE, and values to the e4m3 format with unit scale, as vLLM
does when no calibrated scales are given (8 bits). Neither Hadamard-int3 nor FP8 keeps an fp16 window, and with all three, as with
every method, generated tokens are not quantised.

\section{Per-task results for \mbox{Gemma-3-4B} with chunked prefill}\label{app:gemma}
Table~\ref{tab:gemmatask} breaks down by task the one comparison in which \method{} loses to AATC in official score
(Section~\ref{sec:chunk}).

\begin{table}[h]
\centering
\caption{Gemma-3-4B (development model), chunked prefill with chunks of 2048 tokens, 3 bits. Per LongBench task: number of
questions, percentage of answers identical to the uncompressed model, and change in official score with respect to the uncompressed
model (points, 95\% paired bootstrap interval).}
\label{tab:gemmatask}
\resizebox{\textwidth}{!}{%
\begin{tabular}{lrcccc}
\toprule
 & & \multicolumn{2}{c}{\method{}} & \multicolumn{2}{c}{AATC} \\
\cmidrule(lr){3-4}\cmidrule(lr){5-6}
Task & $n$ & Identical (\%) & $\Delta$score & Identical (\%) & $\Delta$score \\
\midrule
NarrativeQA & 80 & 71.2 & $-1.48$ ($-2.94$, $-0.31$) & 45.0 & $+0.58$ ($-1.76$, $+3.44$) \\
Qasper & 80 & 60.0 & $-0.66$ ($-2.95$, $+1.49$) & 21.2 & $+1.80$ ($-2.53$, $+6.46$) \\
MultiFieldQA-en & 65 & 75.4 & $+3.47$ ($-1.06$, $+8.99$) & 58.5 & $+5.88$ ($+0.89$, $+11.63$) \\
HotpotQA & 80 & 73.8 & $-4.28$ ($-8.95$, $-0.73$) & 46.2 & $+0.21$ ($-4.43$, $+4.56$) \\
2WikiMQA & 80 & 81.2 & $+0.21$ ($-3.50$, $+3.90$) & 50.0 & $+0.95$ ($-2.04$, $+4.05$) \\
MuSiQue & 80 & 65.0 & $-1.59$ ($-4.34$, $-0.07$) & 50.0 & $+2.77$ ($+0.55$, $+5.98$) \\
TREC & 80 & 98.8 & $+1.25$ ($+0.00$, $+3.75$) & 97.5 & $+1.25$ ($+0.00$, $+3.75$) \\
TriviaQA & 80 & 96.2 & $-0.75$ ($-3.75$, $+1.50$) & 95.0 & $+0.27$ ($-3.48$, $+4.02$) \\
SAMSum & 80 & 58.8 & $-0.99$ ($-2.75$, $+0.29$) & 38.8 & $-1.29$ ($-3.37$, $+0.49$) \\
PassageCount & 80 & 88.8 & $+0.00$ ($+0.00$, $+0.00$) & 52.5 & $+0.00$ ($+0.00$, $+0.00$) \\
PassageRetrieval-en & 80 & 72.5 & $+0.00$ ($-3.75$, $+3.75$) & 35.0 & $+3.75$ ($-1.25$, $+10.00$) \\
LCC & 80 & 88.8 & $+0.43$ ($-1.46$, $+2.69$) & 78.8 & $-2.50$ ($-5.45$, $-0.22$) \\
RepoBench-P & 80 & 73.8 & $-1.48$ ($-3.98$, $+0.86$) & 62.5 & $-0.44$ ($-2.76$, $+2.04$) \\
\bottomrule
\end{tabular}}
\end{table}

\end{document}